\documentclass[letterpaper]{article} 
\usepackage{aaai2027}  
\usepackage[hyphens]{url}  
\usepackage{graphicx} 
\usepackage{natbib}  
\usepackage{caption} 
\usepackage{algorithm}
\usepackage{algorithmic}
\usepackage{amssymb}
\usepackage{newfloat}
\usepackage{listings}
\DeclareCaptionStyle{ruled}{labelfont=normalfont,labelsep=colon,strut=off} 
\floatstyle{ruled}
\newfloat{listing}{tb}{lst}{}
\floatname{listing}{Listing}

\usepackage{booktabs}

\title{Temporal Evidence Structuring for Long-Video Question Answering}
\author{
    JungKyoo Shin\textsuperscript{1},
    Eunwoo Kim\textsuperscript{2}\corresponding
}
\affiliations{
    \textsuperscript{1}Department of AI, Chung-Ang University, 
    \textsuperscript{2}School of CSE, Chung-Ang University\\
    neo293@cau.ac.kr, eunwoo@cau.ac.kr
}
\begin{document}
\maketitle
\begin{abstract}
Long-video question answering (QA) often depends on evidence that is sparse, recurrent, or distributed across long temporal intervals.
Recent methods improve visual evidence access by selecting, compressing, or retrieving observations for a vision-language model (VLM), 
while the accessed observations are typically provided without an explicit event-level temporal structure. 
We introduce Temporal Evidence Structuring (TES), a training-free inference framework that constructs a query-conditioned temporal evidence trace before answer prediction.
TES extracts three lightweight appearance-derived cues from a candidate frame sequence, 
local change, long-range recurrence, and within-segment appearance variation,
and verbalizes them as a compact temporal prompt.
Conditioned on this prompt, the first VLM pass organizes question-relevant observations chronologically and distinguishes repeated occurrences.
The second pass then predicts the answer from the same input frames together with the constructed evidence trace.
TES consistently improves inference across multiple VLMs on three long-video QA benchmarks.
These results show that an explicit temporal evidence representation complements visual evidence access by representing event order and recurrence.
\end{abstract}

\begin{figure}[t!]
    \centering
    \includegraphics[width=\columnwidth]{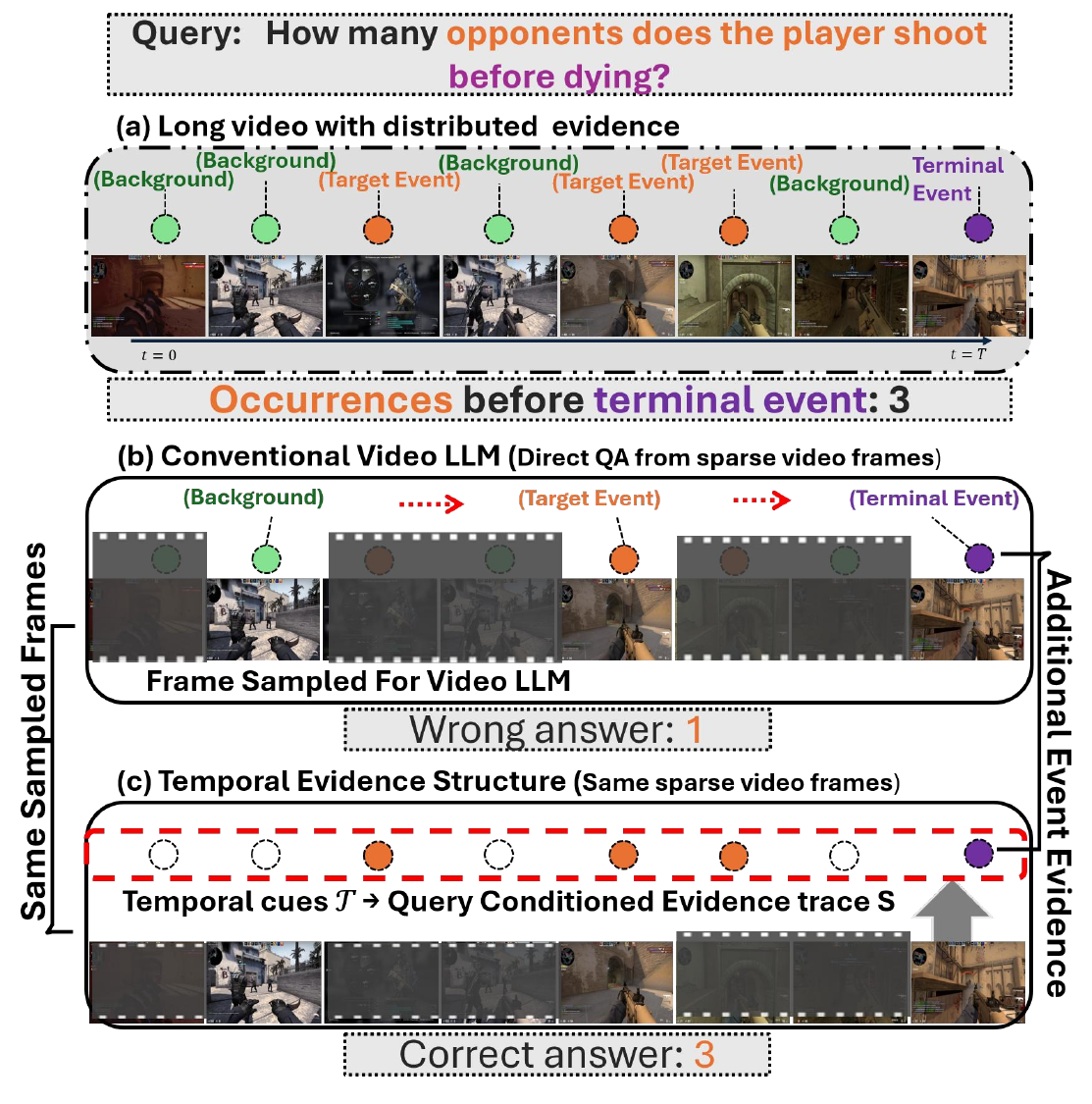}
    \caption{
	\textbf{Motivation for temporal evidence structuring.}
    (a) depicts the event sequence from a long video, in which three orange target-event occurrences appear before the purple terminal event.
    (b) shows a conventional VLM that sparsely samples frames as input, in which the target-event occurrences are only partially visible before the terminal event.
    (c) uses the same sampled frames and adds a temporal evidence trace, marking target-event occurrences before the terminal event.
    This comparison illustrates how TES complements sparse visual access by explicitly organizing temporally distributed evidence before answer prediction.
	}
    \label{fig:motivation}
\end{figure}

\section{Introduction}
Recent vision-language models (VLMs) have increasingly been applied to video understanding and question answering over long-form videos.
Benchmarks such as VideoMME~\cite{fu2025video}, LongVideoBench~\cite{wu2024longvideobench}, and LVBench~\cite{wang2025lvbench} evaluate these capabilities across diverse scenarios and extended temporal contexts.
These benchmarks include questions that require reasoning over events separated by long temporal intervals~\cite{wu2024longvideobench,wang2025lvbench}.
The relevant evidence may therefore be sparse, repeated across distant moments, or distributed over non-contiguous segments.
Answering such questions often depends on identifying the relevant observations and organizing their temporal relationships before predicting an answer.

A major line of recent long-video QA research focuses on improving access to relevant visual evidence.
Representative approaches select informative frames or segments~\cite{tang2025adaptive,sun2025mdp3,zou2025air}, compress redundant visual tokens~\cite{li2024videochat,tao2025dycoke,liu2025video}, or retrieve and index relevant segments for downstream processing~\cite{wang2024videoagent,wang2025videotree,zhang2024simple}.
Existing methods primarily determine which observations are presented to the VLM.
The resulting observations are often provided without an explicit event-level structure, requiring the VLM to infer order, recurrence, and cross-segment dependencies directly from the visual inputs.

Recent diagnostic studies likewise report persistent errors in temporal sequencing and vision-language temporal alignment~\cite{li2025vidhalluc,du2025svlta}.
Our analysis further shows that increasing uniform frame coverage produces a larger gain in the non-temporal average than in the temporal average (Table~\ref{tab:videomme_qwen2_qwen35_weighted}).
This pattern motivates temporal evidence organization as a complementary step to visual evidence access.

Figure~\ref{fig:motivation} illustrates why accessed observations require temporal organization.
A video provides a continuous stream of observations.
A natural language question refers to discrete events and may require operations such as ordering, recurrence identification, or counting.
An event description may correspond to multiple non-contiguous moments, and visually similar observations may represent distinct occurrences.
A temporal evidence trace organizes these observations into event-level entries for subsequent language reasoning.

We introduce Temporal Evidence Structuring (TES), a training-free, two-pass inference framework.
Before answer prediction, TES constructs a temporal evidence trace conditioned on the question.
TES extracts features from candidate frames using a frozen image encoder and computes three temporal cues, change, persistence, and scope.
These cues characterize local transitions, segment duration and
long-range recurrence, and within-segment appearance variation.
TES verbalizes the cue values as a compact temporal prompt that guides the first VLM pass in organizing question-relevant observations chronologically and distinguishing repeated occurrences.
The second pass predicts the answer from the same video input frames together with the resulting evidence trace.
This pipeline makes event-level temporal relationships available as explicit intermediate evidence before final answer prediction.

The experiments show consistent gains over direct inference across the evaluated backbones and benchmarks.
Controlled decomposition identifies explicit evidence construction as
the primary component of the improvement, while correctly aligned temporal cues provide a further gain and corrupted cues reduce performance.
Results across video-duration groups show that TES remains effective for videos of different lengths, and results across question categories defined by reasoning type provide more direct evidence that its gains concentrate on temporally demanding tasks.

Our contributions are threefold,
\begin{itemize}
    \item We formulate temporal evidence organization as a complementary step to visual evidence access in long-video QA.
    \item We introduce TES, a training-free two-pass framework that uses deterministic appearance-derived cues to guide the construction of a query-conditioned temporal evidence trace.
    \item We provide cross-backbone and cross-benchmark results, temporal-category analysis, controlled evidence and cue ablations, and end-to-end cost analysis.
\end{itemize}

\section{Related Work}

\noindent\textbf{Long-video context construction.}
General-purpose video-language models such as Video-LLaVA~\cite{lin2024video},
LLaVA-Video~\cite{zhang2024llava},
LLaVA-OneVision~\cite{li2024llava}, and
Qwen2-VL~\cite{wang2024qwen2}
condition language generation on sampled visual tokens.
The duration and redundancy of long videos motivated methods that construct compact visual contexts for downstream reasoning.
AKS~\cite{tang2025adaptive} selects informative frames,
MDP3~\cite{sun2025mdp3} models query relevance and inter-frame diversity,
AIR~\cite{zou2025air} performs iterative frame selection, and
ReFoCUS~\cite{lee2026refocus} learns selection policies for downstream QA.
VideoAgent~\cite{wang2024videoagent} retrieves indexed video content, and
VideoTree~\cite{wang2025videotree} constructs a hierarchical representation for coarse-to-fine access.
These methods primarily determine which visual observations are made available to the reasoning model.
In contrast, our TES organizes the accessed observations into explicit temporal evidence before answer prediction.

\noindent\textbf{Explicit temporal representation and grounding.}
Temporal representations make timestamps and event boundaries directly accessible to language models.
TimeChat~\cite{ren2024timechat} associates visual content with timestamps through a time-aware encoder and a sliding video Q-Former.
VTimeLLM~\cite{huang2023vtimellm} learns fine-grained temporal boundaries from multi-event video data.
DATE~\cite{yuan2025date} combines textual timestamp tokens with temporally guided visual sampling.
TES follows a training-free inference design in which deterministic
appearance-derived cues guide a frozen VLM to construct event-level
evidence directly from sampled video observations.

\begin{figure*}[t]
\centering
\includegraphics[width=0.9\textwidth]{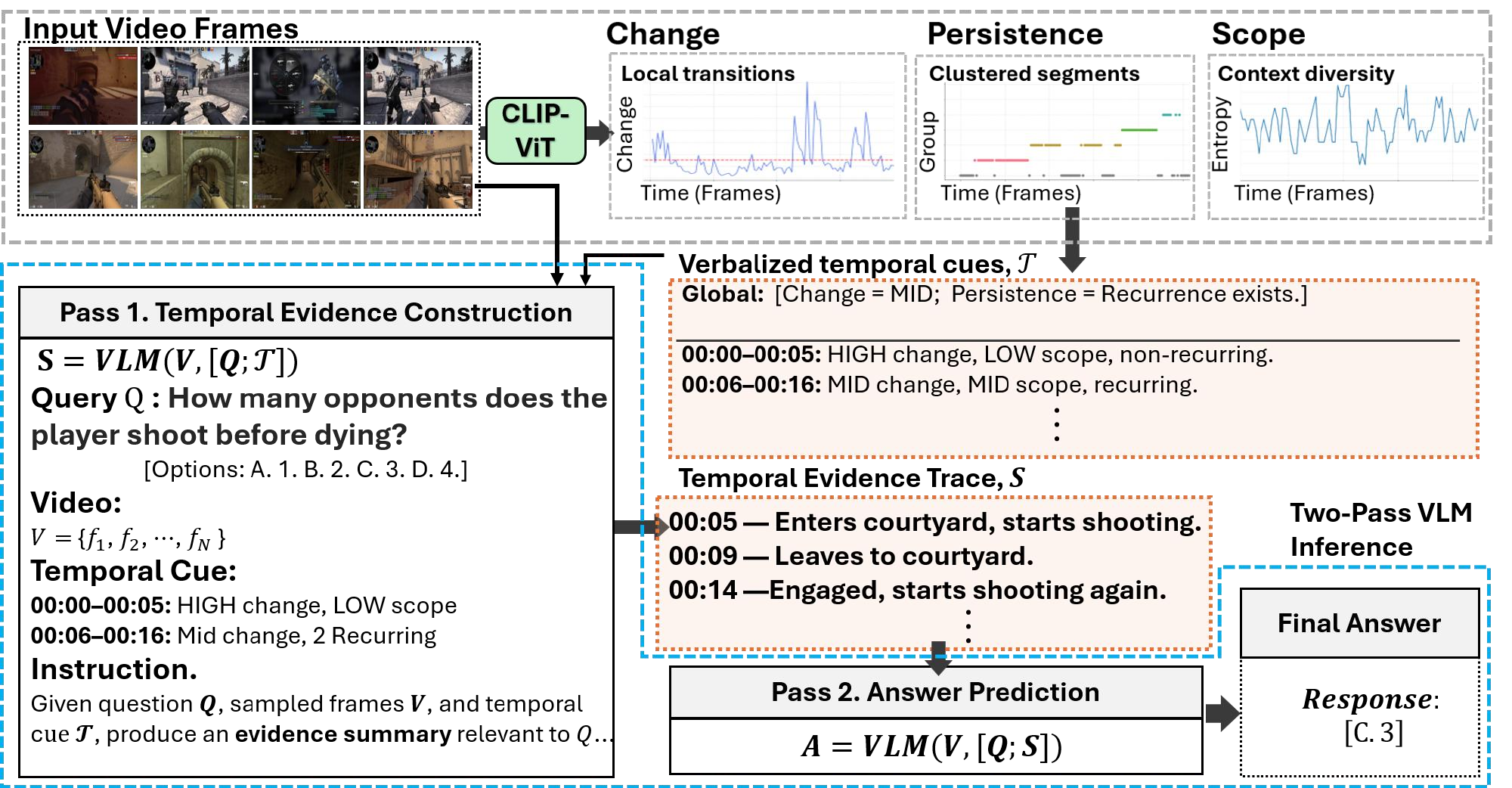}
\caption{
\textbf{Overview of Temporal Evidence Structuring (TES).}
A frozen CLIP image encoder extracts change, persistence, and scope cues
from a candidate frame sequence, which TES verbalizes as a compact
temporal-cue prompt.
In Pass~1, the VLM receives the question, sampled VLM frames, and the
temporal-cue prompt to construct a query-conditioned temporal evidence
trace.
In Pass~2, the same VLM predicts the final answer from the same
sampled frames, the question, and the constructed trace.
These make question-relevant event order, recurrence,
and temporal relations explicit before answer prediction.
}
\label{fig:tes_overview}
\end{figure*}

\noindent\textbf{Evidence construction for video reasoning.}
Intermediate representations can aggregate, select, or organize visual evidence before answer generation.
LLoVi~\cite{zhang2024simple} converts short clips into textual descriptions and applies multi-round summarization.
Chain-of-Shot~\cite{hu2025cos} selects task-relevant shots through test-time visual prompting.
Temporal Chain of Thought~\cite{arnab2026temporal} and VideoChat-A1~\cite{wang2026videochata1} iteratively identify relevant frames before final prediction.
VITED~\cite{lu2025vited} constructs temporally localized evidence chains and trains a VLM to generate them for multi-step reasoning.
Agent-of-Thoughts Distillation~\cite{shi2025aotd} uses specialized vision agents to generate and verify multi-step reasoning traces, which are then distilled into a Video-LLM through instruction tuning.

TES shares the general principle of using
an intermediate language representation.
TES defines the intermediate output as a query-conditioned,
chronologically ordered evidence trace, retains the original VLM frames
during final prediction, and uses measured temporal cues to guide the
organization of repeated and temporally separated observations.
The controlled experiments clearly distinguish the contribution of our evidence construction from that of temporal-cue guidance.

\section{Method}
\label{sec:method}

\subsection{Problem Formulation}
\label{sec:formulation}

Given a video $V=\{f_1,\ldots,f_N\}$, a question $Q$, and a pretrained
VLM $\mathcal{M}$, direct inference over the sampled frame set
$V_B=\{f_{b_1},\ldots,f_{b_B}\}$ predicts
\begin{equation}
A_{\mathrm{dir}}=\mathcal{M}(V_B,Q),
\label{eq:direct}
\end{equation}
where $B$ denotes the number of frames supplied directly to the VLM.
Even when $V_B$ contains relevant observations, the VLM must infer
event-level order, recurrence, and cross-segment dependencies directly
from the sampled frames.

The proposed Temporal Evidence Structuring (TES) separates evidence construction from answer prediction.
TES computes appearance-derived temporal cues from a separate candidate frame sequence $C$ and deterministically verbalizes them as a temporal-cue prompt $\mathcal{T}$.
It first constructs
\begin{equation}
S=\mathcal{M}(V_B,[Q;\mathcal{T}]),
\label{eq:evidence}
\end{equation}
where $[\,;\,]$ denotes concatenation and $S$ is the query-conditioned temporal evidence trace.
Then, it predicts
\begin{equation}
A=\mathcal{M}(V_B,[Q;S]).
\label{eq:answer}
\end{equation}
The sampled frame set $V_B$ remains available to condition final prediction on both the visual observations and the constructed evidence trace.
Figure~\ref{fig:tes_overview} summarizes the pipeline.

\subsection{Appearance-Derived Temporal Cues}
\label{sec:cues}
TES computes three deterministic appearance-derived cues, \textit{change, persistence}, and \textit{scope}, without assigning semantic event labels.
The cues characterize where appearance transitions occur, how long a visual context persists and whether it reappears later, and how broadly visual appearance varies within each temporal segment.

We uniformly sample a candidate frame sequence
$C=\{\tilde f_1,\ldots,\tilde f_n\}$ at approximately one frame per second
and encode each frame using a frozen CLIP ViT-B/16 encoder
$\mathcal{E}$~\cite{radford2021learning}, obtaining normalized frame embeddings as
\begin{equation}
x_i
=
\frac{\mathcal{E}(\tilde f_i)}
{\|\mathcal{E}(\tilde f_i)\|_2},
\qquad
i=1,\ldots,n.
\label{eq:frame_embedding}
\end{equation}
The candidate sequence $C$ is used only for cue extraction and is not passed directly to the VLM.
Accordingly, $B$ counts only the frames processed by the VLM and excludes the candidate frames encoded for cue extraction.

\noindent \textbf{Change} measures local appearance-transition intensity between adjacent candidate frames as
\begin{equation}
c_i
=
1-\cos(x_i,x_{i+1}),
\qquad
i=1,\ldots,n-1.
\label{eq:change}
\end{equation}
We apply a median filter to the change sequence and select high-scoring local maxima under a duration-adaptive segment budget. 
The selected peaks serve as boundary-like points that partition the
candidate frame sequence into contiguous temporal segments
$\mathcal{G}=\{g_1,\ldots,g_m\}$.

\noindent \textbf{Persistence}
records both segment duration and recurrence across
temporally separated segments.
The duration of each segment is obtained directly from its temporal
boundaries.
To identify recurring visual contexts, we mean-pool the frame embeddings
within each segment $g_j$ and normalize the resulting segment prototype:
\begin{equation}
\mu_j
=
\frac{1}{|g_j|}
\sum_{i\in g_j}x_i,
\qquad
z_j
=
\frac{\mu_j}{\|\mu_j\|_2}.
\label{eq:segment_embedding}
\end{equation}
We compute cosine similarities between segment prototypes $z_j$ and
$z_k$.
Temporally adjacent segments are excluded because their similarity may
reflect local continuity.
TES constructs an undirected recurrence graph whose nodes are temporal
segments and whose edges connect non-adjacent segment pairs with
similarity above a video-adaptive threshold.
Connected components containing at least two segments define recurrence
groups, and their members receive a shared identifier.
The temporal prompt therefore records each segment's duration and, when
applicable, its recurrence-group identifier.

\noindent \textbf{Scope}
characterizes the breadth of the local appearance distribution
within each temporal segment.
Using the normalized segment prototype $z_j$, we compute the similarity between
each frame embedding and its corresponding segment prototype as
\begin{equation}
r_{j,i}
=
\cos(x_i,z_j),
\qquad
i\in g_j.
\label{eq:scope_similarity}
\end{equation}
We form a fixed histogram of these similarities and define the
segment-level scope score as the Shannon entropy of the resulting
empirical distribution:
\begin{equation}
d_j
=
-\sum_{k=1}^{K_s}
p_{j,k}\log p_{j,k},
\label{eq:scope}
\end{equation}
where $p_{j,k}$ is the normalized histogram mass in the $k$-th bin.
A larger $d_j$ indicates greater dispersion in frame-to-prototype
similarities, which we use as a proxy for appearance variation within
the segment.

\subsection{Verbalizing Temporal Cues}
\label{sec:verbalization}
TES serializes the measured cues into a compact temporal-cue prompt $\mathcal{T}$.
Each temporal segment is represented by its time interval, a coarse duration descriptor, change and scope tags, and, when applicable, a recurrence flag and group identifier.
Segment-level change and scope values are ranked within each video,
the bottom 20\% are labeled \texttt{LOW}, the top 20\% are labeled
\texttt{HIGH}, and the remaining values are labeled \texttt{MID}.
We use this three-level partition as a fixed, compact encoding of relative cue strength.
The prompt also includes coarse video-level summaries of transition patterns and recurrence tendency.
The details on cue-extraction hyperparameters, recurrence-threshold and fallback rules, scope-histogram configuration, and complete prompt serialization templates are provided in the  supplementary material.

\subsection{Evidence Construction and Answering}
\label{sec:evidence_construction}
The Video LLM first receives the question $Q$, the sampled frame set $V_B$, and the temporal-cue prompt $\mathcal{T}$ (Pass 1).
A fixed instruction requests the model to present concrete, question-relevant visual evidence in chronological order and to separate repeated or temporally distant occurrences when needed.
The resulting output is the query-conditioned temporal evidence trace $S$ in Equation~\ref{eq:evidence}.

In Pass~2, the Video LLM receives the same sampled frame set $V_B$, the question $Q$, and the evidence trace $S$. 
The trace provides an event-level textual organization of the accessed observations, and final prediction is conditioned on both the retained visual input and the constructed trace.
The pipeline uses the frozen VLM without parameter updates or task-specific training.

\begin{table*}[t]
\centering
\small
\setlength{\tabcolsep}{4.5pt}
\caption{
\textbf{Main results on VideoMME and LongVideoBench(LVB-val).}
Bold indicates the best result within each multi-method backbone block.
Results marked with $\dagger$ are quoted from the original papers,
and all unmarked rows are reproduced in our evaluation pipeline.
``VLM fr.'' counts frames processed directly by the VLM.
}
\label{tab:main_results}
\begin{tabular}{lllrrrr}
\toprule
& & & \multicolumn{3}{c}{\textbf{VideoMME}} & \textbf{LVB-val} \\
\cmidrule(lr){4-6}
\cmidrule(l){7-7}
\textbf{Backbone}
& \textbf{Method}
& \textbf{VLM fr.}
& \textbf{Long}
& \textbf{Medium}
& \textbf{Short}
& \textbf{Acc.} \\
\midrule

GPT-4V~\cite{gpt4v}
& Uniform$^\dagger$ & 384
& 53.5 & 55.8 & 70.5 & 60.7 \\

\midrule
Qwen2-VL-7B~\cite{wang2024qwen2}
& Uniform & 32
& 45.1 & 49.1 & 62.3 & 55.5 \\

& AKS~\cite{tang2025adaptive} & 32
& 47.1 & 50.5 & 63.2 & 60.5 \\

& Q-Frame$^\dagger$~\cite{zhang2025q}
& 44
& 48.3 & \textbf{57.1} & \textbf{69.4} & 58.4 \\

& TES (Ours) & 32
& \textbf{50.1}
& 56.7
& 63.5
& \textbf{62.7} \\

\midrule
Qwen3.5-9B~\cite{qwen35}
& Uniform & 32
& 54.6 & 60.2 & 72.6 & 62.1 \\

& TES (Ours) & 32
& \textbf{58.6}
& \textbf{67.3}
& \textbf{79.3}
& \textbf{66.0} \\

\midrule
LLaVA-Video-7B~\cite{zhang2024llava}
& Uniform & 32
& 49.7 & 55.8 & 64.0 & 58.9 \\

& AKS~\cite{tang2025adaptive} & 32
& 53.1 & 59.1 & 67.1 & 62.7 \\

& TES (Ours) & 32
& \textbf{55.1}
& \textbf{60.9}
& \textbf{68.8}
& \textbf{65.1} \\

\midrule
GPT-4o~\cite{hurst2024gpt}
& Uniform & 32
& 55.2 & 61.0 & 71.4 & 61.8 \\

& Q-Frame$^\dagger$~\cite{zhang2025q} & 8
& 57.6 & 63.8 & 69.9 & 58.6 \\

& TES (Ours) & 32
& \textbf{59.1}
& \textbf{64.4}
& \textbf{77.9}
& \textbf{62.4} \\

\midrule
LLaVA-OV~\cite{li2024llava}
& Uniform & 32
& 48.8 & 55.7 & 70.4 & 56.6 \\

& AKS~\cite{tang2025adaptive} & 32
& 48.8 & 55.1 & 68.1 & 59.3 \\

& MDP3$^\dagger$~\cite{sun2025mdp3} & 8
& 49.6 & 57.6 & 71.8 & 59.0 \\

& ReFoCUS$^\dagger$~\cite{lee2026refocus} & 32
& \textbf{53.4} & 61.7 & 72.8 & 57.9 \\

& TES (Ours) & 32
& 52.9
& \textbf{62.3}
& \textbf{73.1}
& \textbf{61.8} \\

\bottomrule
\end{tabular}
\end{table*}

\begin{table}[t!]
\centering
\small
\setlength{\tabcolsep}{4.5pt}
\caption{
\textbf{Results on LVBench.}
All results are reproduced under the same evaluation
pipeline.
}
\label{tab:lvbench_results}
\resizebox{\columnwidth}{!}{%
\begin{tabular}{llrr}
\toprule
\textbf{Backbone}
& \textbf{Method}
& \textbf{VLM fr.}
& \textbf{LVBench} \\
\midrule

Qwen2-VL-7B~\cite{wang2024qwen2}
& Uniform & 32 & 36.1 \\
& AKS~\cite{tang2025adaptive} & 32 & 38.9 \\
& TES (Ours) & 32 & \textbf{41.0} \\

\midrule
LLaVA-OV~\cite{li2024llava}
& Uniform & 32 & 38.6 \\
& AKS~\cite{tang2025adaptive} & 32 & 43.5 \\
& TES (Ours) & 32 & \textbf{45.4} \\

\bottomrule
\end{tabular}}
\end{table}

\section{Experiments}
\label{sec:experiments}
\subsection{Experimental Setup}
\label{sec:setup}

We evaluate TES on VideoMME~\cite{fu2025video},
LongVideoBench~\cite{wu2024longvideobench}, and
LVBench~\cite{wang2025lvbench}.
For VideoMME, we report accuracy on the Long, Medium, and Short subsets,
and for LongVideoBench, we report validation accuracy on validation set (LVB-val).
All metrics are reported as accuracy (\%).

The VideoMME and LVB-val evaluation covers five VLM backbones:
Qwen2-VL-7B~\cite{wang2024qwen2}, Qwen3.5-9B~\cite{qwen35},
LLaVA-Video-7B~\cite{zhang2024llava},
GPT-4o~\cite{hurst2024gpt}, and
LLaVA-OneVision~\cite{li2024llava}.
The LVBench evaluation uses Qwen2-VL-7B and LLaVA-OneVision.
All reproduced Uniform, AKS~\cite{tang2025adaptive}, and TES results use
32 VLM frames.
TES separately encodes a candidate sequence sampled at approximately
one frame per second using a frozen CLIP to construct the temporal-cue
prompt.

For some compared methods, we reproduced the results under our evaluation pipeline.
Because the methods differ in backbone, frame allocation, and
benchmark coverage, superiority claims are limited to matched
reproduced settings.
TES is training-free and uses the same decoding and answer-parsing
procedure as its corresponding uniform-inference baseline.

\subsection{Main Results}
\label{sec:main_results}

Table~\ref{tab:main_results} reports results on VideoMME and
LongVideoBench.
TES improves the 32-frame Uniform baseline across all evaluated
backbones and metrics.
Averaged over five backbones, the improvement is 4.9\% across the three
VideoMME duration subsets and 4.6\% on LVB-val.
The largest average VideoMME gain appears on the Medium subset, and the
Long-subset gains remain consistently positive across backbones.
These results show that TES is effective across different model
architectures and video-length groups.

TES also provides substantial improvements with Qwen3.5-9B, the most
recent backbone included in our evaluation.
It improves the Long, Medium, and Short subsets by 4.0\%, 7.1\%, and
6.7\%, respectively, and improves LVB-val by 3.9\%.
This result indicates that the benefit of TES is not limited to earlier
VLM generations.

Comparisons with existing methods show task-dependent strengths.
Within the Qwen2-VL-7B block, Q-Frame performs best on the Medium and
Short subsets using 4 high-, 8 medium-, and 32 low-resolution frames,
whereas TES performs best on Long and LVB-val.
Within the LLaVA-OneVision block, ReFoCUS achieves the highest Long
accuracy, and TES leads on Medium, Short, and LVB-val.
TES therefore remains competitive with methods using specialized frame
allocations and, in some cases, additional training, without requiring
task-specific learning.

GPT-4o provides a useful within-backbone comparison.
The reported Q-Frame setting improves over Uniform on the Long and
Medium subsets but falls below it on Short and LVB-val.
TES improves all four metrics over the same 32-frame Uniform baseline.
The VideoMME duration subsets indicate video length, not the temporal
reasoning requirements of individual questions.
We therefore interpret the duration-wise results as evidence of
applicability across video lengths.

On LVBench (Table~\ref{tab:lvbench_results}), TES improves over
Uniform by 4.9\% and 6.8\% and over AKS by 2.1\% and 1.9\% with
Qwen2-VL-7B and LLaVA-OneVision, respectively.

\begin{table}[t]
\centering
\small
\setlength{\tabcolsep}{4.5pt}
\caption{
\textbf{Accuracy--latency trade-off on LongVideoBench.}
All variants use the same LLaVA-Video-7B backbone, hardware, and
evaluation pipeline.
End-to-end latency (total over LVB-val) includes all preprocessing and inference stages.
}
\label{tab:accuracy_latency}
\begin{tabular}{lrrrr}
\toprule
\textbf{Method}
& \textbf{VLM fr.}
& \textbf{Passes}
& \textbf{Acc. (\%)}
& \textbf{Latency (s)} \\
\midrule
Direct & 32       & 1 & 58.9 & 1353.8 \\
Direct & 128      & 1 & 61.1 & 4635.5 \\
Ours    & 32  & 2 & \textbf{65.1} & 3286.6 \\
\bottomrule
\end{tabular}
\end{table}

\begin{table*}[t]
\centering
\caption{
\textbf{Cue, evidence, and verbalization ablations.}
Accuracy (\%) on LongVideoBench with LLaVA-Video-7B.
Parts (a)--(d) vary the cue components, cue-to-segment alignment,
question conditioning, and prompt verbalization, respectively.
}
\label{tab:ablation_combined}

\setlength{\tabcolsep}{2.4pt}
\renewcommand{\arraystretch}{1.08}

\begin{minipage}[t]{0.22\textwidth}
\vspace{0pt}
\centering
\footnotesize
\textbf{(a) Cue components}\\[1mm]
\begin{tabular}{@{}lr@{}}
\toprule
\textbf{Variant} & \textbf{Acc.} \\
\midrule
No cues          & 62.8 \\
Change only      & 64.1 \\
Persistence only & 64.5 \\
Scope only       & 63.2 \\
All cues         & \textbf{65.1} \\
\bottomrule
\end{tabular}
\end{minipage}
\hfill
\begin{minipage}[t]{0.22\textwidth}
\vspace{0pt}
\centering
\footnotesize
\textbf{(b) Cue alignment}\\[1mm]
\begin{tabular}{@{}lr@{}}
\toprule
\textbf{Variant} & \textbf{Acc.} \\
\midrule
No cues       & 62.8 \\
Shuffled cues & 61.1 \\
Random cues   & 60.4 \\
Aligned cues  & \textbf{65.1} \\
\bottomrule
\end{tabular}
\end{minipage}
\hfill
\begin{minipage}[t]{0.25\textwidth}
\vspace{0pt}
\centering
\footnotesize
\textbf{(c) Question conditioning}\\[1mm]
\begin{tabular}{@{}lr@{}}
\toprule
\textbf{Variant} & \textbf{Acc.} \\
\midrule
Direct QA         & 58.9 \\
Question-agnostic & 64.3 \\
Query-conditioned & \textbf{65.1} \\
\bottomrule
\end{tabular}
\end{minipage}
\hfill
\begin{minipage}[t]{0.28\textwidth}
\vspace{0pt}
\centering
\footnotesize
\textbf{(d) Verbalization}\\[1mm]
\begin{tabular}{@{}cccc@{}}
\toprule
\textbf{Tags} & \textbf{Local} & \textbf{Global} & \textbf{Acc.} \\
\midrule
$\times$     & $\checkmark$ & $\times$     & 63.6 \\
$\checkmark$ & $\times$     & $\times$     & 64.0 \\
$\checkmark$ & $\checkmark$ & $\times$     & 64.6 \\
$\times$     & $\checkmark$ & $\checkmark$ & 64.2 \\
$\checkmark$ & $\checkmark$ & $\checkmark$ & \textbf{65.1} \\
\bottomrule
\end{tabular}
\end{minipage}
\end{table*}

\begin{table}[t]
\centering
\footnotesize
\setlength{\tabcolsep}{2.2pt}
\caption{
\textbf{Decomposition of evidence construction and temporal-cue guidance.}
Accuracy on LongVideoBench with LLaVA-Video-7B.
All variants use the same input $V_B$.
The cue prompt $\mathcal{T}_B$ is computed from $V_B$, while
$\mathcal{T}$ is computed from the 1-fps CLIP scan.
$\pi(S)$: shuffled entries; $S'$: trace of another video.
}
\label{tab:evidence_decomposition}
\begin{tabular*}{\columnwidth}{@{\extracolsep{\fill}}lccr@{}}
\toprule
\textbf{Variant} & \textbf{Pass-1 output} & \textbf{Final inference} & \textbf{Acc.} \\
\midrule
\multicolumn{4}{@{}l}{\textit{Single pass}} \\
Direct QA          & --                                   & $\mathcal{M}(V_B,Q)$                   & 58.9 \\
Cue-guided QA      & --                                   & $\mathcal{M}(V_B,[Q;\mathcal{T}])$     & 61.4 \\
\midrule
\multicolumn{4}{@{}l}{\textit{Two passes}} \\
Question-blind     & $\mathcal{M}(V_B)$                   & $\mathcal{M}(V_B,[Q;S])$               & 62.0 \\
Evidence-only      & $\mathcal{M}(V_B,Q)$                 & $\mathcal{M}(V_B,[Q;S])$               & 62.8 \\
Preliminary answer & $\mathcal{M}(V_B,[Q;\mathcal{T}])$   & $\mathcal{M}(V_B,[Q;\mathcal{T};A])$   & 63.1 \\
TES (32f cues)     & $\mathcal{M}(V_B,[Q;\mathcal{T}_B])$ & $\mathcal{M}(V_B,[Q;S])$               & 63.8 \\
TES                & $\mathcal{M}(V_B,[Q;\mathcal{T}])$   & $\mathcal{M}(V_B,[Q;S])$               & \textbf{65.1} \\
\midrule
\multicolumn{4}{@{}l}{\textit{Controls on the TES trace in Pass 2}} \\
Trace only         & $\mathcal{M}(V_B,[Q;\mathcal{T}])$   & $\mathcal{M}([Q;S])$                   & 61.5 \\
Shuffled trace     & $\mathcal{M}(V_B,[Q;\mathcal{T}])$   & $\mathcal{M}(V_B,[Q;\pi(S)])$          & 56.8 \\
Swapped trace      & $\mathcal{M}(V_B,[Q;\mathcal{T}])$   & $\mathcal{M}(V_B,[Q;S'])$              & 51.1 \\
\bottomrule
\end{tabular*}
\end{table}

\begin{table}[t]
\centering
\small
\setlength{\tabcolsep}{3.5pt}
\caption{
\textbf{Comparison with reasoning-oriented methods} on LVB-val with
LLaVA-Video-7B.
$\ddagger$: our adapted re-implementation.
}
\label{tab:reasoning_comparison}
\begin{tabular}{lrrr}
\toprule
\textbf{Method} & \textbf{Calls} & \textbf{VLM fr.} & \textbf{Acc.} \\
\midrule
Direct                           & 1  & 32         & 58.9 \\
Time-LLM-style$^\ddagger$        & 1  & 32         & 60.3 \\
VTG-LLM-style$^\ddagger$         & 1  & 32         & 61.0 \\
CoF-style$^\ddagger$             & 1  & 64         & 62.4 \\
Describe-then-answer$^\ddagger$  & 2  & 32         & 62.0 \\
Evidence-only                    & 2  & 32         & 62.8 \\
Self-refinement$^\ddagger$       & 3  & 32         & 63.0 \\
TES (Ours)                       & 2  & 32         & 65.1 \\
\midrule
TCoT$^\ddagger$                        & 13 & $\leq$120  & 65.9 \\
TCoT + TES                       & 14 & $\leq$120  & \textbf{67.3} \\
\bottomrule
\end{tabular}
\end{table}

\subsection{Accuracy--Latency Trade-off}
\label{sec:efficiency}

Table~\ref{tab:accuracy_latency} compares TES with direct frame scaling
under matched experimental settings.
Increasing direct-inference input from 32 to 128 frames raises accuracy
from 58.9\% to 61.1\%, but substantially increases latency.
TES achieves the highest accuracy of 65.1\% at 3286.6 seconds,
outperforming 128-frame direct inference with 29.1\% lower latency.
This comparison shows that temporal evidence organization can use the
available visual observations more effectively than increasing frame
coverage alone.
TES is 2.43 times slower than 32-frame direct inference, mostly
due to Pass~1 (CLIP, 473 frames per video on average, takes 1.6\% of the runtime).

\subsection{Cue, Evidence, and Verbalization Analysis}
\label{sec:cue_analysis}
Table~\ref{tab:ablation_combined} reports four ablations.
\textbf{(a)} With query-conditioned evidence construction fixed, each
single cue improves over the no-cue variant (62.8\%), with change at
64.1\%, persistence at 64.5\%, and scope at 63.2\%.
Cue pairs reach 64.0 to 64.9\%, the best being change with
persistence, and all cues give 65.1\%.
\textbf{(b)} Shuffled cues permute the measured tags across segments, and
random cues draw tags from the same vocabulary.
They reach 61.1\% and 60.4\%, below the no-cue setting (62.8\%), whereas
aligned cues reach 65.1\%, so the gain depends on the correspondence
between cues and their temporal locations.
\textbf{(c)} A question-agnostic Pass~1, which keeps the cue prompt but
describes the video without the question, reaches 64.3\%, and question
conditioning raises this to 65.1\%.
\textbf{(d)} Tags are \texttt{LOW}/\texttt{MID}/\texttt{HIGH} labels,
Local denotes temporally ordered segment entries (without them, tags form
an unordered list), and Global denotes video-level descriptors.
Removing the tags or the global descriptors lowers accuracy from 65.1\% to
64.2\% and 64.6\%, respectively.
Finally, accuracy stays within 64.8 to 65.3\% when the recurrence cutoff (1 to
5\%) and minimum cosine similarity (0.75 to 0.85) are varied.

\subsection{Decomposing Evidence Construction and Cue Guidance}
\label{sec:decomposition}
Table~\ref{tab:evidence_decomposition} isolates the contributions of
evidence construction and temporal-cue guidance.
Directly adding the temporal-cue prompt to answer prediction improves
accuracy from 58.9\% to 61.4\%.
Constructing an evidence trace without temporal-cue guidance reaches
62.8\%, showing that evidence construction provides the larger gain
among the two isolated components.
Using a preliminary answer as intermediate text reaches 63.1\%, while
full TES reaches 65.1\%.
The additional gain over the preliminary-answer variant indicates that an evidence-oriented intermediate representation is more effective than passing an initial answer to the second pass. 
With two VLM calls on the same 32 frames, adding cues computed from those frames raises accuracy from 62.8\% to 63.8\%. Computing the cues from the denser 1-fps scan raises accuracy by a further 1.3\% to 65.1\%.
Cues add 2.3\% even when Pass~1 does not see the question (62.0\% to 64.3\%, the question-agnostic variant in Table~\ref{tab:ablation_combined}), indicating that the cue gain does not come from answer leakage.
In the Pass-2 controls, the trace alone reaches 61.5\%, and retaining the frames adds 3.6\%.
A shuffled trace or a trace from another video falls below direct inference, which shows that the answers depend on the trace, although this does not verify the correctness of the trace.

\begin{figure*}[t]
\centering
\includegraphics[width=0.80\textwidth]{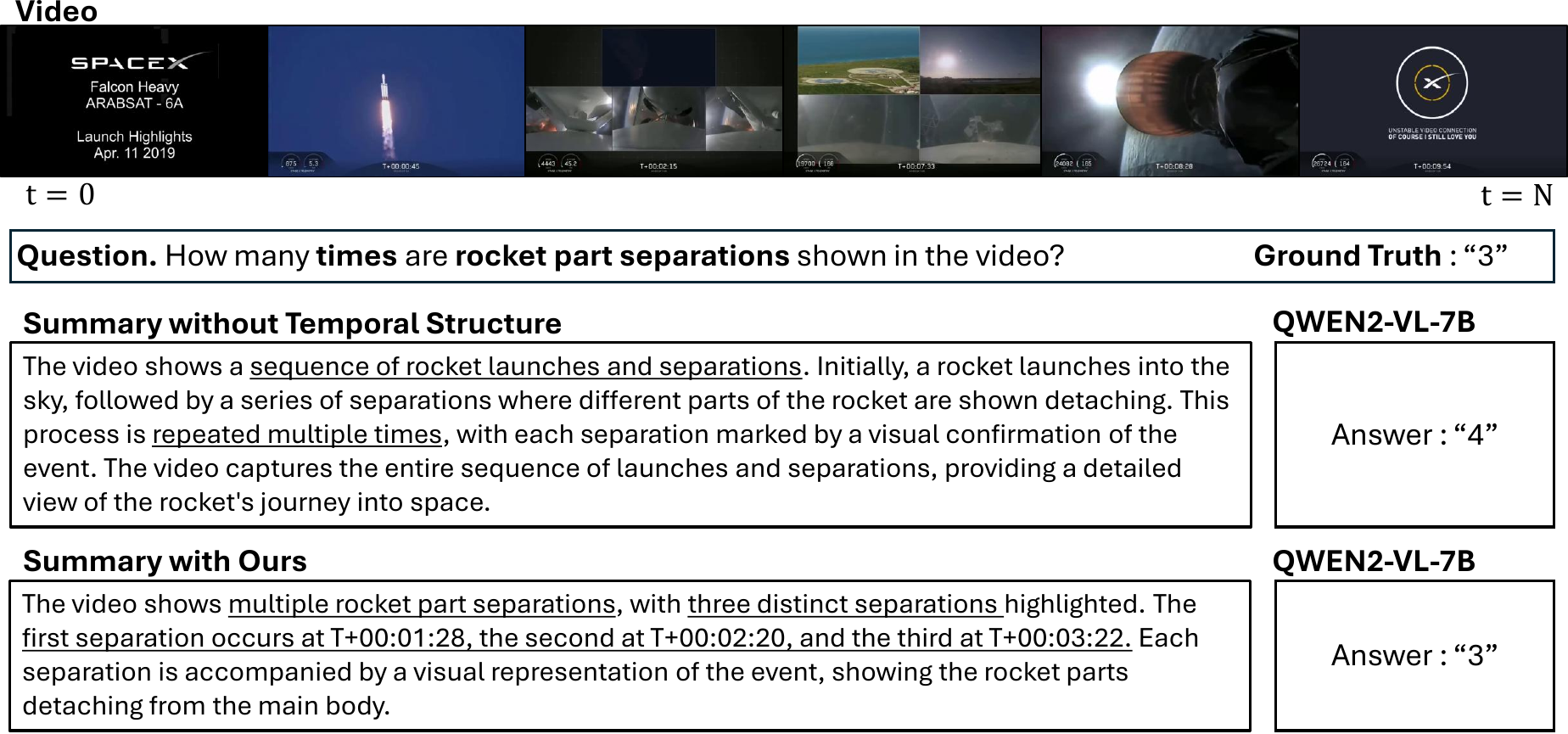}
\caption{
\textbf{Qualitative example of repeated-event counting from VideoMME.}
Without temporal evidence structuring, the intermediate description
recognizes that rocket-part separations occur repeatedly but does not
enumerate the individual occurrences.
TES instead organizes three temporally distinct separation events and
associates each with a coarse temporal reference.
The resulting evidence trace directs the same VLM toward the
question-relevant event instances and yields the correct answer.
}
\label{fig:qualitative_recurrence}
\end{figure*}
\subsection{Comparison with Reasoning-Oriented Methods}
\label{sec:reasoning_comparison}
Table~\ref{tab:reasoning_comparison} compares TES with other
inference-time reasoning strategies under the same split, input, and
answer parser.
The $\ddagger$ rows adapt Time-LLM~\cite{timellm} (temporal statistics),
VTG-LLM~\cite{vtgllm} (timestamp tags), CoF~\cite{cof} (evidence-frame
citation), LLoVi-style describe-then-answer, and self-refinement as
training-free prompts.
With two VLM calls, TES exceeds all of them, as well as our adapted
VideoTree~\cite{wang2025videotree} (64.6\%).
TCoT is 0.8\% higher with an average of 13 calls and up to 120 frames, and applying TES to its selected frames adds 1.4\%, indicating that the two are complementary.

\begin{table}[t!]
\centering
\footnotesize
\setlength{\tabcolsep}{2.7pt}
\caption{
\textbf{Category-wise accuracy on VideoMME.}
The 4f, 16f, and 32f columns denote uniform frame sampling.
Average rows are weighted by question count.
}
\label{tab:videomme_qwen2_qwen35_weighted}
\begin{tabular}{@{}lrrrrrrrr@{}}
\toprule
&
& \multicolumn{5}{c}{Qwen2-VL-7B}
& \multicolumn{2}{c}{Qwen3.5-9B} \\
\cmidrule(lr){3-7}
\cmidrule(l){8-9}
Category
& \#Q
& 4f
& 16f
& 32f
& AKS
& TES
& 32f
& TES \\
\midrule

Action Reas.
& 285
& 48.8 & 53.7 & 53.3 & 55.1 & 67.0
& 60.7 & 73.3 \\

Counting
& 268
& 25.7 & 31.3 & 29.5 & 32.8 & 49.3
& 48.1 & 62.3 \\

Temporal Reas.
& 177
& 36.2 & 35.0 & 37.3 & 29.9 & 45.2
& 58.8 & 65.5 \\

\midrule
Temporal Avg.
& 730
& 37.3 & 40.9 & 40.7 & 41.0 & 55.2
& 55.6 & 67.4 \\

\midrule
Object Reas.
& 454
& 54.8 & 53.3 & 55.1 & 48.0 & 54.0
& 65.4 & 64.1 \\

Spatial Reas.
& 56
& 64.3 & 75.0 & 82.1 & 76.8 & 76.8
& 83.9 & 76.8 \\

Attribute Perc.
& 222
& 57.7 & 67.1 & 70.3 & 69.8 & 73.9
& 78.8 & 79.3 \\

\midrule
Non-temporal Avg.
& 732
& 56.4 & 59.1 & 61.7 & 56.8 & 61.9
& 70.9 & 69.7 \\

\bottomrule
\end{tabular}
\end{table}

\subsection{Category-wise Analysis}
\label{sec:category_analysis}
Table~\ref{tab:videomme_qwen2_qwen35_weighted} analyzes the distribution
of TES gains across temporal and non-temporal question categories.
Action Reasoning, Counting, and Temporal Reasoning form the
temporal group, and Object Reasoning, Spatial Reasoning, and Attribute
Perception form the non-temporal group. Other categories are excluded.

With Qwen2-VL-7B, TES increases the weighted temporal average from
40.7\% to 55.2\%.
This improvement is substantially larger than those obtained by
increasing uniform frame coverage or applying AKS, with the largest gains
appearing in Counting and Action Reasoning.
The weighted non-temporal average remains nearly unchanged at 61.7\% for
32-frame Uniform and 61.9\% for TES.

Qwen3.5-9B exhibits the same concentration of gains.
TES increases the temporal average from 55.6\% to 67.4\%, while the
non-temporal average changes slightly from 70.9\% to 69.7\%.
Across both backbones, the category-level results show that TES primarily
benefits questions requiring evidence accumulation, separation of
repeated occurrences, and temporal ordering.
The benefit does not extend to Spatial Reasoning (82.1\% and 83.9\% to 76.8\% on 56 questions), as global appearance cues may obscure spatial detail.

\subsection{Qualitative Analysis}
\label{sec:qualitative}
Figure~\ref{fig:qualitative_recurrence} shows a repeated-event
counting question with Qwen2-VL-7B.
Without temporal structuring, the intermediate description states only
that rocket-part separations repeat, and the model overcounts (``4'').
The TES trace lists three occurrences with the on-screen timecodes of the
sampled frames (transcribed from visible overlays, not estimated by TES),
and the model answers ``3.''

\section{Conclusion}
We presented Temporal Evidence Structuring (TES), a training-free framework
that organizes accessed visual observations into a query-conditioned
temporal evidence trace before answer prediction, guided by lightweight
appearance-derived temporal cues.
Across five VLM backbones and three long-video QA benchmarks, TES
consistently improves direct inference, with the largest gains on
questions that require temporal reasoning, and it complements iterative
frame selection.
The cues do not identify semantic events. They remain sensitive to camera motion and to visually similar yet distinct events, can reduce accuracy on spatial questions, and the resulting trace may omit or misrepresent relevant observations.
That such intentionally simple cues yield consistent gains nonetheless indicates that even coarse appearance-based temporal structure facilitates the organization of distributed visual evidence.

\section{Acknowledgments}
This work was supported in part by the National Research Foundation of
Korea (NRF) grant funded by the Korea government (MSIT) (RS-2026-25483307)
and in part by the Institute of Information \& Communications Technology
Planning \& Evaluation (IITP) grant funded by the Korea government (MSIT)
[RS-2021-II211341, Artificial Intelligence Graduate School Program
(Chung-Ang University)].
\bibliography{aaai2027}
\end{document}